\documentclass[journal]{IEEEtran}

\usepackage{booktabs}
\usepackage{amsmath}
\usepackage{amssymb}
\usepackage{dsfont} 
\usepackage{graphicx}

\usepackage{tabularx}
\usepackage{array}
\usepackage{bm}

\usepackage{float}

\usepackage{xcolor}
\usepackage{hyperref}
\hypersetup{
  colorlinks = true,
  linkcolor  = blue!60!black,    
  citecolor  = green!40!black,   
  urlcolor   = magenta!60!black  
}

\usepackage[caption=false,font=footnotesize,labelformat=simple]{subfig}
\usepackage{tikz}
\usetikzlibrary{arrows.meta,backgrounds,fit}

\begin{document}

\title{Augmenting LSTM performance on financial time series forecasting via architecture search}

\author{Gianluca~Peri$^{1,2}$, Francesco~D'Angelo$^{1}$, Andrea~Nocentini$^{3}$, Pier~Paolo~Panti$^{3}$, and~Duccio~Fanelli$^{1,2}$\\[1ex]
{\small\itshape
$^{1}$Department of Physics and Astronomy, University of Florence\\
$^{2}$INFN, Florence\\
$^{3}$Tecnolink, Sigma Lab\par}%
}

\maketitle

\begin{abstract}
Modern machine learning models for financial time series forecasting, e.g. DeepLOB \cite{Zhang2018DeepLOBDC}, leverage \textit{ad hoc} architectures, characterized by strong inductive biases, to achieve state-of-the-art performance. We show that the architectural tailoring can be avoided, with minimal performance losses, by deploying appropriate \textsc{nas} (\textit{Neural Architecture Search}) techniques on \textsc{lstm} (\textit{Long Short-Term Memory}) models. The result of this novel paradigm is a machine learning framework capable of working on diverse kinds of financial time series data (e.g. \textit{top-of-the-book} data, \textit{full LOB}, etc.) without any adjustments. Furthermore, our benchmarking efforts employ the lens of \textit{classification-with-rejection} \cite{elyaniv2010foundations, geifman2017selective}, that to the best of the authors' knowledge has not been used before in this context, despite its relevance for it.
\end{abstract}


\section{Introduction}
\label{sec:introduction}

High-frequency financial time series forecasting, in the context of machine learning, is usually conceptualized as a ternary classification task: given a time series that encodes the state of the market as an input (e.g. the past $100$ \textit{Limit Order Book} updates) the objective is to predict if the future prices will noticeably move up, go down, or stay unchanged within a given bound interval. The application of machine learning to this domain has long been characterized by the deployment of \textit{ad hoc} models (e.g. DeepLOB, \textsc{hlob}, etc.~\cite{Zhang2018DeepLOBDC, briola2025hlob}), specifically structured to handle one kind of time series encoding of the state of the market. This tailoring to one specific input structure, although effective, can act as a bottleneck: a plethora of distinct strategies exist to efficiently encode the information on the market (e.g. \textit{trade-and-quote}, \textit{top-of-the-book}, \textit{full-lob}), each coming with its own advantages and disadvantages. Limiting a machine learning framework to just one of these options can hinder its future applicability to other forecasting contexts. In this work, we leverage the \textsc{lstm} architecture \cite{hochreiter1997lstm} as a reference scaffold to introduce a novel generalist alternative to the tailoring paradigm, dubbed \textit{spectral} \textsc{lstm} (\textsc{slstm}).

Like standard \textsc{lstm}s, spectral \textsc{lstm}s are not bound to a specific feature structure; instead, they are designed to be input-agnostic. The novelty of \textsc{slstm}s comes from the integration of a neural architecture search paradigm inside the \textsc{lstm} model. Concretely, standard neural models (such as \textsc{lstm}s) learn how to perform the supplied tasks by iteratively optimizing their parameters (weights); they are, however, unable to modify their architecture on the fly, i.e. during training. The topology of the model is usually selected at the start of the training process and kept subsequently fixed; in other words, it does not undergo the same fine-tuning procedure reserved for the weights. \textit{Neural Architecture Search} (\textsc{nas}) is the subfield of machine learning devoted to addressing this limitation; it encompasses techniques that optimize model topology on the training data, enabling a more flexible training process.

In this work, we integrated inside \textsc{lstm}s a \textsc{nas} technique called \textsc{sparcs} (\textit{Spectral Architecture Search}). This latter method leverages the spectral structure of the neural graph to perform a neuron-wise architecture search \cite{peri2025sparcs} (see Appendix \ref{app:spectral-param} and Appendix \ref{app:sparcs} for a detailed explanation). We show that \textsc{slstm}s not only outperform standard \textsc{lstm}s, but also closely match the performance of tailored models in regions of practical interest for high-frequency trading—specifically, regimes of low \textit{coverage} and high \textit{selective accuracy}~\cite{elyaniv2010foundations, geifman2017selective}.
In practice, some market regimes allow for more accurate forecasting than others, and when uncertainty is high, market actors can choose to abstain from action. Properly trained neural classifiers capture this predictive confidence in their output logits, enabling the selection of low-coverage, high-confidence operating regions. Despite its practical relevance, evaluating models in these regimes with dedicated metrics (e.g., accuracy-coverage profiles) is still rare in the literature on neural LOB forecasting, a gap this work aims to address by establishing these evaluation practices.

The rest of the paper is structured as follows: in Section \ref{sec:methods} the novel spectral \textsc{lstm} model is explained in detail; in Section \ref{sec:results} we compare the performances of \textsc{slstm}s against \textsc{lstm}s on the standard economic forecasting benchmark \textsc{fi-2010}, and we also consider the comparison with DeepLOB, a model that incorporates \textit{ad hoc} convolutional layers with the so called \textit{inception module} (i.e. an architectural component devised to handle this kind of LOB data). As anticipated, we will present a detailed comparison, reporting not only the naive test accuracy results but also the full accuracy-coverage profiles of the models. Finally, in Section \ref{sec:conclusions} the results are discussed and future research directions outlined.

\section{Methods}
\label{sec:methods}

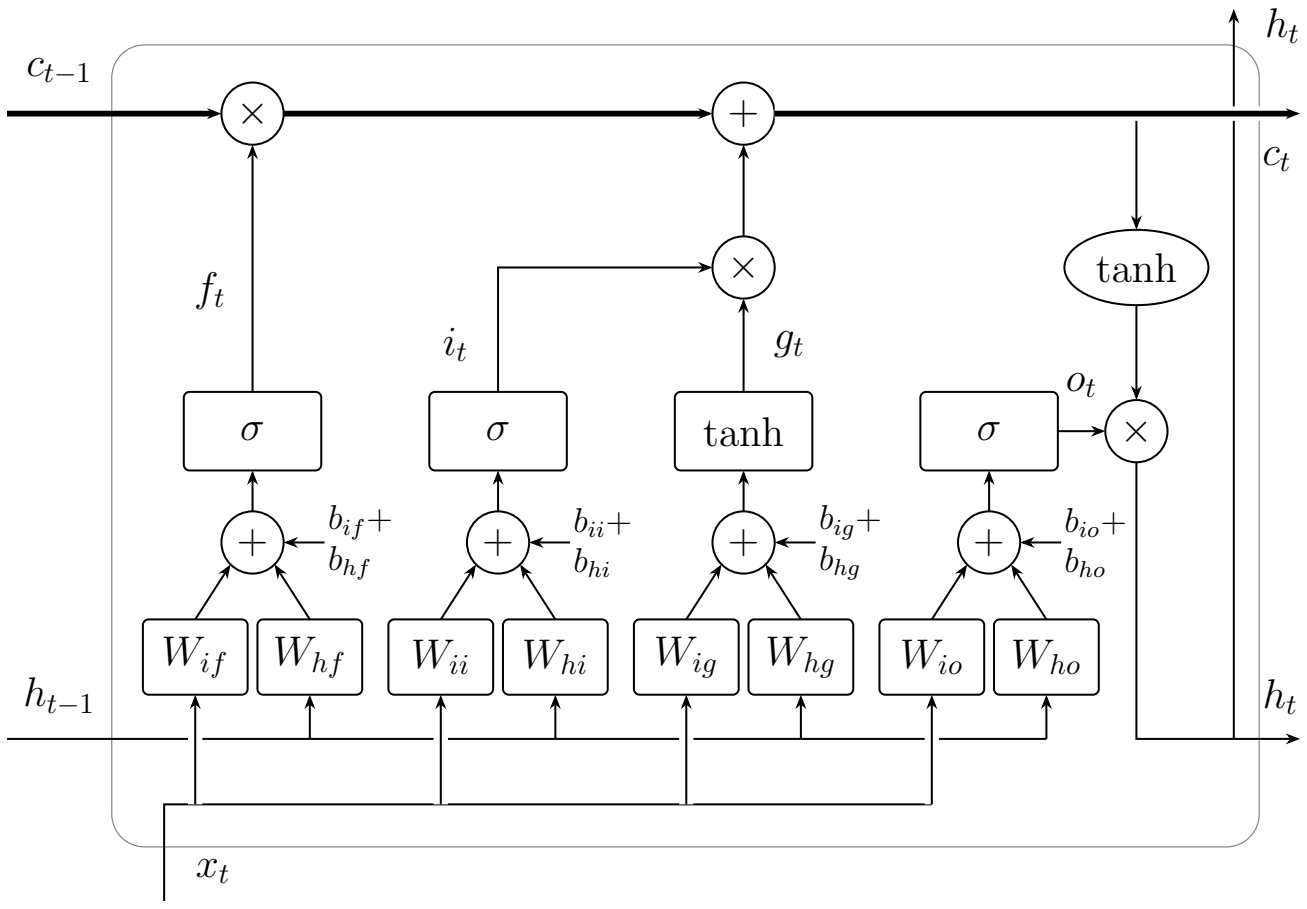
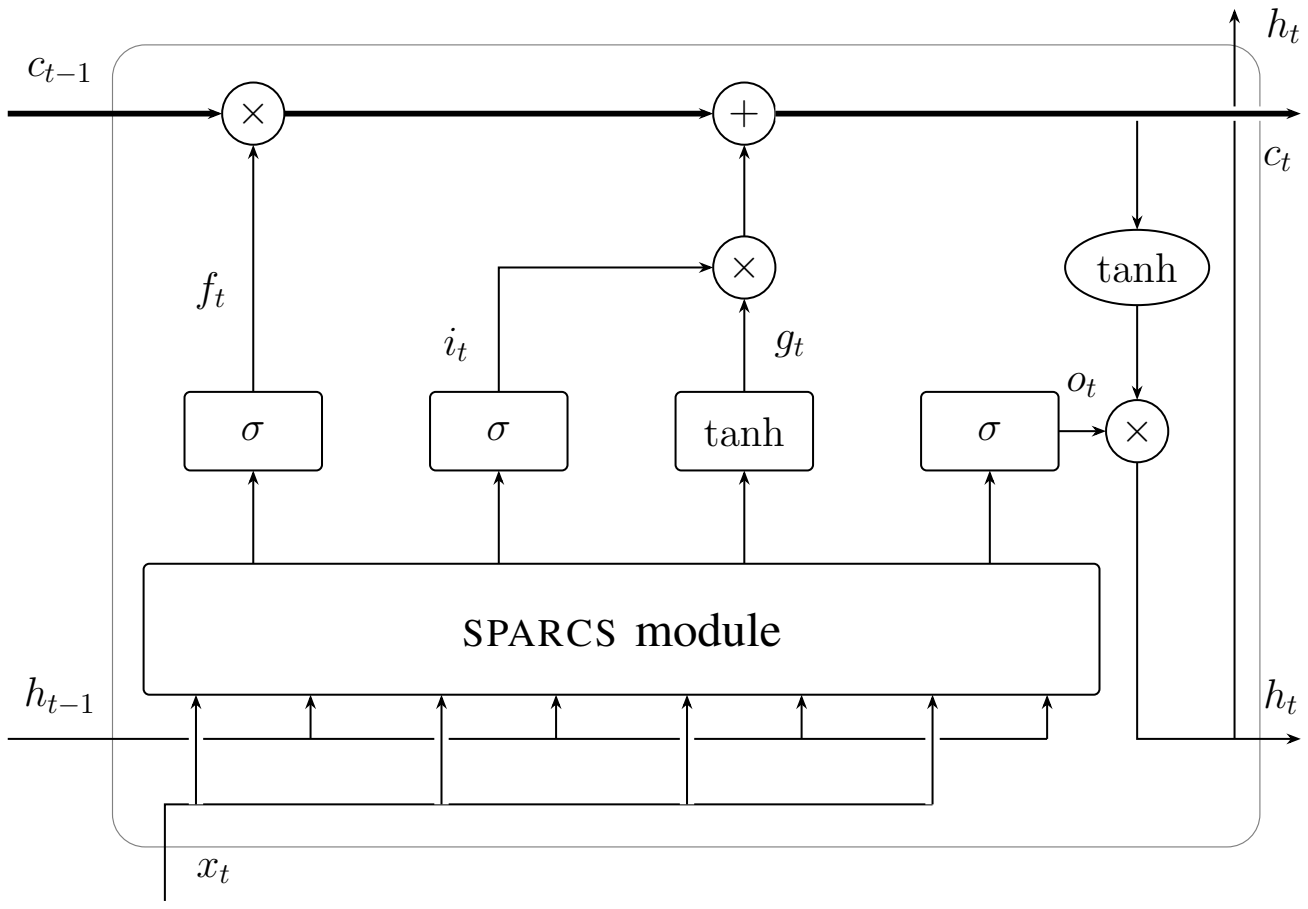
\begin{figure*}[t]
    \centering
    \subfloat[\textsc{lstm} cell.\label{fig:lstm_cell}]{\resizebox{0.48\textwidth}{!}{
\begin{tikzpicture}[
    x=0.02cm, y=-0.02cm,
    >={Stealth[length=5pt]},
    wire/.style={line width=0.7pt},
    flow/.style={wire, ->},
    cell/.style={line width=2pt},
    over/.style={preaction={draw, white, line width=5pt}},
    box/.style={draw, line width=0.7pt, rounded corners=2pt},
    every node/.append style={font=\Large}, 
  ]

  \draw[gray, rounded corners=0.4cm] (64,22) rectangle (765,512);

  \draw[wire] (0,446) -- (635,446);                    
  \draw[wire] (96,545) -- (96,486) -- (565,486);       

  \foreach \x/\k/\act in {150/f/\sigma, 300/i/\sigma, 450/g/\tanh, 600/o/\sigma}{
    \draw[flow, over] (\x-35,486) -- (\x-35,419);
    \draw[flow]       (\x+35,446) -- (\x+35,419);
    \draw[box] (\x-67,373) rectangle (\x-3,419);  \node at (\x-35,396) {$W_{i\k}$};
    \draw[box] (\x+3,373)  rectangle (\x+67,419); \node at (\x+35,396) {$W_{h\k}$};
    \draw[flow] (\x-35,373) -- (\x-13.4,339.4);
    \draw[flow] (\x+35,373) -- (\x+13.4,339.4);
    \draw[flow] (\x+44,326) -- (\x+19,326);
    \node[anchor=west, align=left, font=\large, inner sep=1pt] at (\x+44,326) {$b_{i\k}+$\\$b_{h\k}$};
    \draw[wire] (\x,326) circle[radius=19];  \node at (\x,326) {$+$};
    \draw[flow] (\x,307) -- (\x,282);
    \draw[box] (\x-42,234) rectangle (\x+42,282); \node at (\x,258) {$\act$};
  }

  \draw[flow] (150,234) -- (150,83);                   
  \draw[flow] (300,234) -- (300,158) -- (431,158);     
  \draw[flow] (450,234) -- (450,177);                  
  \draw[flow] (642,258) -- (671,258);                  
  \node at (124,172)   {$f_t$};
  \node at (274,205)   {$i_t$};
  \node at (478,205)   {$g_t$};
  \node at (656.5,230) {$o_t$};
  \draw[wire] (150,64)  circle[radius=19]; \node at (150,64)  {$\times$};
  \draw[wire] (450,158) circle[radius=19]; \node at (450,158) {$\times$};

  \draw[flow] (690,64) -- (690,135);                   
  \draw[wire] (690,158) ellipse[x radius=44, y radius=23];
  \node at (690,158) {$\tanh$};
  \draw[flow] (690,181) -- (690,239);
  \draw[wire] (690,258) circle[radius=19]; \node at (690,258) {$\times$};
  \draw[flow] (690,277) -- (690,446) -- (790,446);     
  \draw[flow] (749.5,446) -- (749.5,0);                

  \draw[cell, ->] (0,64) -- (131,64);                  
  \draw[cell, ->] (169,64) -- (431,64);
  \draw[flow] (450,139) -- (450,83);                   
  \draw[wire] (450,64) circle[radius=19]; \node at (450,64) {$+$};
  \draw[cell, ->, over] (469,64) -- (790,64);          

  \node at (32,38)      {$c_{t-1}$};
  \node at (32,420)     {$h_{t-1}$};
  \node at (126,527)    {$x_t$};
  \node at (776,92)     {$c_t$};
  \node at (778,420)    {$h_t$};
  \node at (779.5,10)   {$h_t$};
\end{tikzpicture}}}
    \hfill
    \subfloat[\textsc{slstm} cell.\label{fig:slstm_cell}]{\resizebox{0.48\textwidth}{!}{
\begin{tikzpicture}[
    x=0.02cm, y=-0.02cm,
    >={Stealth[length=5pt]},
    wire/.style={line width=0.7pt},
    flow/.style={wire, ->},
    cell/.style={line width=2pt},
    over/.style={preaction={draw, white, line width=5pt}},
    box/.style={draw, line width=0.7pt, rounded corners=2pt},
    every node/.append style={font=\Large}, 
  ]

  \draw[gray, rounded corners=0.4cm] (64,22) rectangle (765,512);

  \draw[wire] (0,446) -- (635,446);                    
  \draw[wire] (96,545) -- (96,486) -- (565,486);       

  \foreach \x/\k/\act in {150/f/\sigma, 300/i/\sigma, 450/g/\tanh, 600/o/\sigma}{
    \draw[flow, over] (\x-35,486) -- (\x-35,419);
    \draw[flow]       (\x+35,446) -- (\x+35,419);
    \draw[flow] (\x,339) -- (\x,282);
    \draw[box] (\x-42,234) rectangle (\x+42,282); \node at (\x,258) {$\act$};
  }
  \draw[box] (83,339) rectangle (667,419);
  \node at (375,379) {\LARGE \textsc{sparcs} module};

  \draw[flow] (150,234) -- (150,83);                   
  \draw[flow] (300,234) -- (300,158) -- (431,158);     
  \draw[flow] (450,234) -- (450,177);                  
  \draw[flow] (642,258) -- (671,258);                  
  \node at (124,172)   {$f_t$};
  \node at (274,205)   {$i_t$};
  \node at (478,205)   {$g_t$};
  \node at (656.5,230) {$o_t$};
  \draw[wire] (150,64)  circle[radius=19]; \node at (150,64)  {$\times$};
  \draw[wire] (450,158) circle[radius=19]; \node at (450,158) {$\times$};

  \draw[flow] (690,64) -- (690,135);                   
  \draw[wire] (690,158) ellipse[x radius=44, y radius=23];
  \node at (690,158) {$\tanh$};
  \draw[flow] (690,181) -- (690,239);
  \draw[wire] (690,258) circle[radius=19]; \node at (690,258) {$\times$};
  \draw[flow] (690,277) -- (690,446) -- (790,446);     
  \draw[flow] (749.5,446) -- (749.5,0);                

  \draw[cell, ->] (0,64) -- (131,64);                  
  \draw[cell, ->] (169,64) -- (431,64);
  \draw[flow] (450,139) -- (450,83);                   
  \draw[wire] (450,64) circle[radius=19]; \node at (450,64) {$+$};
  \draw[cell, ->, over] (469,64) -- (790,64);          

  \node at (32,38)      {$c_{t-1}$};
  \node at (32,420)     {$h_{t-1}$};
  \node at (126,527)    {$x_t$};
  \node at (776,92)     {$c_t$};
  \node at (778,420)    {$h_t$};
  \node at (779.5,10)   {$h_t$};
\end{tikzpicture}}}
    \caption{Schematics of (a) a standard \textsc{lstm} cell and (b) a spectral \textsc{lstm} cell, in which the linear maps producing the gates' pre-activations are replaced by a single \textsc{sparcs} module.}
    \label{fig:cells}
\end{figure*}

Long Short-Term Memory networks (\textsc{LSTM}s)~\cite{hochreiter1997lstm, gers2000forget, greff2017odyssey, pytorch_lstm} are a kind of recurrent neural architecture specifically engineered to mitigate the \textit{vanishing/exploding gradient} problem~\cite{bengio1994learning, pascanu2013difficulty}, i.e. the main problem that afflicts recurrent models, via the deployment of a shielded long-term memory channel. Concretely, this architecture is characterized by the following forward pass:

\begin{equation}
\label{eq:lstm}
\begin{aligned}
i_t &= \sigma(W_{ii} x_t + b_{ii} + W_{hi} h_{t-1} + b_{hi}) \\
f_t &= \sigma(W_{if} x_t + b_{if} + W_{hf} h_{t-1} + b_{hf}) \\
g_t &= \tanh(W_{ig} x_t + b_{ig} + W_{hg} h_{t-1} + b_{hg}) \\
o_t &= \sigma(W_{io} x_t + b_{io} + W_{ho} h_{t-1} + b_{ho}) \\
c_t &= f_t \odot c_{t-1} + i_t \odot g_t \\
h_t &= o_t \odot \tanh(c_t)
\end{aligned}
\end{equation}
where $x_t,h_{t-1},c_{t-1}$ are the cell's inputs at time $t$, that lead to the production of the states $c_t,h_t$; $\sigma$ denotes the logistic sigmoid function, and $\odot$ the element-wise (Hadamard) product. A graphical depiction of the inner workings of an \textsc{lstm} cell is reported in Figure~\ref{fig:lstm_cell}.

\begin{figure*}[t]
    \centering
    \begin{tikzpicture}[
    font=\small,
    >={Stealth[length=1.5mm,width=1.1mm]},
    /utils/exec={%
      \definecolor{ink}{HTML}{1F2328}%
      \definecolor{wire}{HTML}{A7ADB4}%
      \definecolor{inW}{HTML}{2F6DB0}%
      \definecolor{outW}{HTML}{D2851E}},
    neuron/.style  = {circle, draw=ink, line width=0.6pt,
                      minimum size=4.6mm, inner sep=0pt, fill=white},
    hidden/.style  = {neuron, line width=0.9pt},
    ghost/.style   = {neuron, draw=wire, dashed, line width=0.5pt},
    wire31/.style  = {->, draw=wire, line width=0.45pt},
    wire21/.style  = {->, draw=inW,  line width=0.6pt},
    wire32/.style  = {->, draw=outW, line width=0.6pt},
    lab/.style     = {anchor=west, inner sep=1pt, text=ink},
    panelname/.style = {anchor=south west, inner sep=0pt,
                        font=\normalsize\bfseries, text=ink},
    panelbox/.style  = {draw=wire!70!ink, line width=0.6pt,
                        rounded corners=3mm},
    eqbox/.style     = {fill=wire!16, draw=none, rounded corners=2mm,
                        inner xsep=2.2mm, inner ysep=1.6mm},
  ]

  \def\xout{1.55}
  \def\xhid{0.78}
  \def\yhid{1.62}
  \def\xeq{3.64}
  \def\pad{0.22}

  \begin{scope}[local bounding box=A]
    \foreach \i/\y in {1/1.05, 2/0.35, 3/-0.35, 4/-1.05}
      \node[neuron] (a-in\i) at (0,\y) {};
    \foreach \k/\y in {1/0.7, 2/0, 3/-0.7}
      \node[neuron] (a-out\k) at (\xout,\y) {};
    
    \node[ghost] (a-hup) at (\xhid, \yhid) {};
    \node[ghost] (a-hdn) at (\xhid,-\yhid) {};

    \begin{scope}[on background layer]
      \foreach \i in {1,...,4}
        \foreach \k in {1,...,3}
          \draw[wire31] (a-in\i) -- (a-out\k);
    \end{scope}

    \foreach \k in {1,...,3}
      \node[lab] at ([xshift=1.5mm]a-out\k.east) {$\lambda^{(3)}_{\k}\neq 0$};
    \node[lab, text=wire!60!ink] at ([xshift=1.5mm]a-hdn.east)
      {$\mathcal{L}^{(2)} = 0$};

    \node[lab] (a-eq31) at (\xeq,0.7)
      {$\mathcal{W}_{31}=\mathcal{L}^{(3)}\,\phi^{(2)}\,\phi^{(1)}$};
    \begin{scope}[on background layer]
      \node[eqbox, fit=(a-eq31)] {};
    \end{scope}

    \node[panelname] at (-0.23,2.1) {(a)\enspace Before training};
  \end{scope}

  \begin{scope}[xshift=7.38cm, local bounding box=B]
    \foreach \i/\y in {1/1.05, 2/0.35, 3/-0.35, 4/-1.05}
      \node[neuron] (b-in\i) at (0,\y) {};
    \foreach \k/\y in {1/0.7, 2/0, 3/-0.7}
      \node[neuron] (b-out\k) at (\xout,\y) {};
    
    \node[hidden] (b-hup) at (\xhid, \yhid) {};
    \node[hidden] (b-hdn) at (\xhid,-\yhid) {};

    \begin{scope}[on background layer]
      \foreach \i in {1,...,4}
        \foreach \k in {1,...,3}
          \draw[wire31] (b-in\i) -- (b-out\k);
      \foreach \i in {1,...,4} {
        \draw[wire21] (b-in\i) -- (b-hup);
        \draw[wire21] (b-in\i) -- (b-hdn);
      }
      \foreach \k in {1,...,3} {
        \draw[wire32] (b-hup) -- (b-out\k);
        \draw[wire32] (b-hdn) -- (b-out\k);
      }
    \end{scope}

    \foreach \k in {1,...,3}
      \node[lab] at ([xshift=1.5mm]b-out\k.east) {$\lambda^{(3)}_{\k}\neq 0$};
    \node[lab] at ([xshift=1.5mm]b-hup.east) {$\lambda^{(2)}_{j'}\neq 0$};
    \node[lab] at ([xshift=1.5mm]b-hdn.east) {$\lambda^{(2)}_{j''}\neq 0$};

    \node[lab] (b-eq31) at (\xeq,0.7)
      {$\mathcal{W}_{31}=\bigl(\mathcal{L}^{(3)}\,\phi^{(2)}-\phi^{(2)}\,\mathcal{L}^{(2)}\bigr)\,\phi^{(1)}$};
    \node[lab] (b-eq21) at (\xeq,0)
      {$\textcolor{inW}{\mathcal{W}_{21}}=-\mathcal{L}^{(2)}\,\phi^{(1)}$};
    \node[lab] (b-eq32) at (\xeq,-0.7)
      {$\textcolor{outW}{\mathcal{W}_{32}}=\phi^{(2)}\,\mathcal{L}^{(2)}-\mathcal{L}^{(3)}\,\phi^{(2)}$};
    \begin{scope}[on background layer]
      \node[eqbox, fit=(b-eq31)(b-eq21)(b-eq32)] {};
    \end{scope}

    \node[panelname] at (-0.23,2.1) {(b)\enspace After training};
  \end{scope}

  \path (A.north) ++(0,\pad) coordinate (top)
        (A.south) ++(0,-\pad) coordinate (bot);
  \draw[panelbox] ([xshift=-\pad cm]A.west |- bot)
               rectangle ([xshift=\pad cm]A.east |- top);
  \draw[panelbox] ([xshift=-\pad cm]B.west |- bot)
               rectangle ([xshift=\pad cm]B.east |- top);
\end{tikzpicture}
    \caption{Depiction of the three-layer \textsc{sparcs} module (the one used in spectral \textsc{lstm} cells, see Figure \ref{fig:cells}) before (panel (a), left) and after (panel (b), right) a standard training run for which deep non-linear connections prove to be useful. In such a run, as a result of the optimization process, some eigenvalues ($\lambda _{j'}^{(2)},\lambda _{j''}^{(2)}$) move away from $0$, despite the $\ell_1$ regularization term acting on them. The end product is the emergence of non-linear bundles of connections (blue, orange) linking the input neurons to the output neurons via some hidden nodes.}
    \label{fig:sparcs}
\end{figure*}
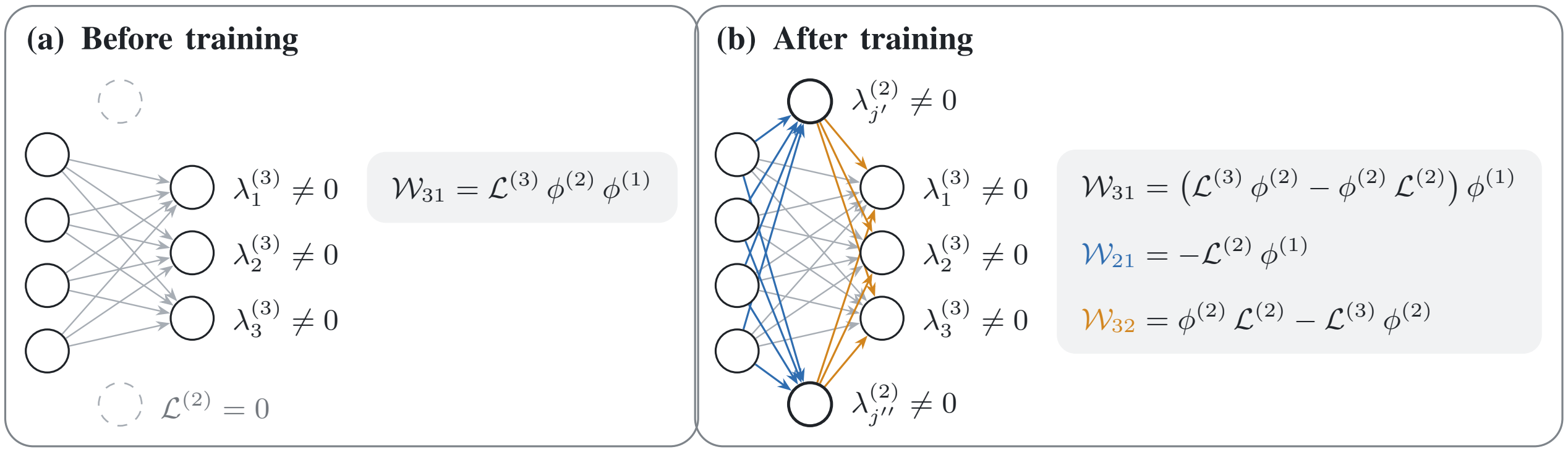

Considering the short term cell inputs $x_t,h_{t-1}$ as a single concatenated vector $\tilde{x}_t=[x_t;h_{t-1}]$, it is easy to see that the intermediate quantities $i_t,f_t,g_t,o_t$ can be viewed as $\tilde{\sigma}(\tilde{W}\tilde{x}_t+\tilde{b})$, where $\tilde{\sigma}$ is the appropriate element-wise nonlinearity, and
\begin{equation}
\tilde{W} =
\begin{bmatrix}
W_{ii} & W_{hi} \\
W_{if} & W_{hf} \\
W_{ig} & W_{hg} \\
W_{io} & W_{ho}
\end{bmatrix},
\qquad
\tilde{b} =
\begin{bmatrix}
b_{ii} + b_{hi} \\
b_{if} + b_{hf} \\
b_{ig} + b_{hg} \\
b_{io} + b_{ho}
\end{bmatrix}.
\end{equation}
Given this structure a straightforward way to augment the expressivity of this architecture, without compromising the integrity of the long term memory $c_t$, is to substitute $\tilde{W}$ with a more complex nonlinear mapping. This augmentation can be performed adaptively, in an only-if-needed fashion, by considering the global spectral reparameterization of a 3 layer \textsc{mlp} (equipped with a \textit{ReLU} nonlinearity on the hidden nodes):
\begin{equation}
\begin{aligned}
\mathcal{W}_{21} &= \phi^{(1)} \mathcal{L}^{(1)} - \mathcal{L}^{(2)} \phi^{(1)} \\
\mathcal{W}_{32} &= \phi^{(2)} \mathcal{L}^{(2)} - \mathcal{L}^{(3)} \phi^{(2)} \\
\mathcal{W}_{31} &= \left( \mathcal{L}^{(3)} \phi^{(2)} - \phi^{(2)} \mathcal{L}^{(2)} \right) \phi^{(1)},
\label{eq:sparcs-module}
\end{aligned}
\end{equation}
with $\mathcal{L}^{(i)},\phi^{(i)}$ being the generalized eigenvalues and eigenvectors of the neural graph \cite{giambagli2021machine, peri2025sparcs} (see Appendix \ref{app:spectral-param} for a full description of the spectral parameterization).
Indeed, setting $\mathcal{L}^{(1)} = 0$ and initializing $\mathcal{L}^{(2)} = 0$ yields an adaptive augmentation scheme in which the intensity is controlled by an $\ell_1$ regularization parameter $r$ applied to $\mathcal{L}^{(2)}$. This method is termed \textsc{sparcs} (\textit{Spectral Architecture Search}) \cite{peri2025sparcs}, see Figure \ref{fig:sparcs} for a graphical depiction of the method (see also Appendix \ref{app:sparcs} for further information); the resulting cell is displayed in Figure~\ref{fig:slstm_cell}. Notably, the initial topology of the \textsc{slstm} is equivalent to that of a standard \textsc{lstm} cell, since all hidden neurons in the \textsc{sparcs} module \eqref{eq:sparcs-module} are inactive at the onset of training. In this sense, an \textsc{slstm} is a strict extension of its standard counterpart. Furthermore, the architecture search takes place only inside the spectral module, i.e. in a region of the cell far away from the gated interactions with the long term memory channel $c_t$, thus ensuring that no evolution of the topology will break the protected flow of information taking place in the upper part of the cell. 

\section{Results}
\label{sec:results}

\begin{figure*}
    \includegraphics[width=\linewidth]{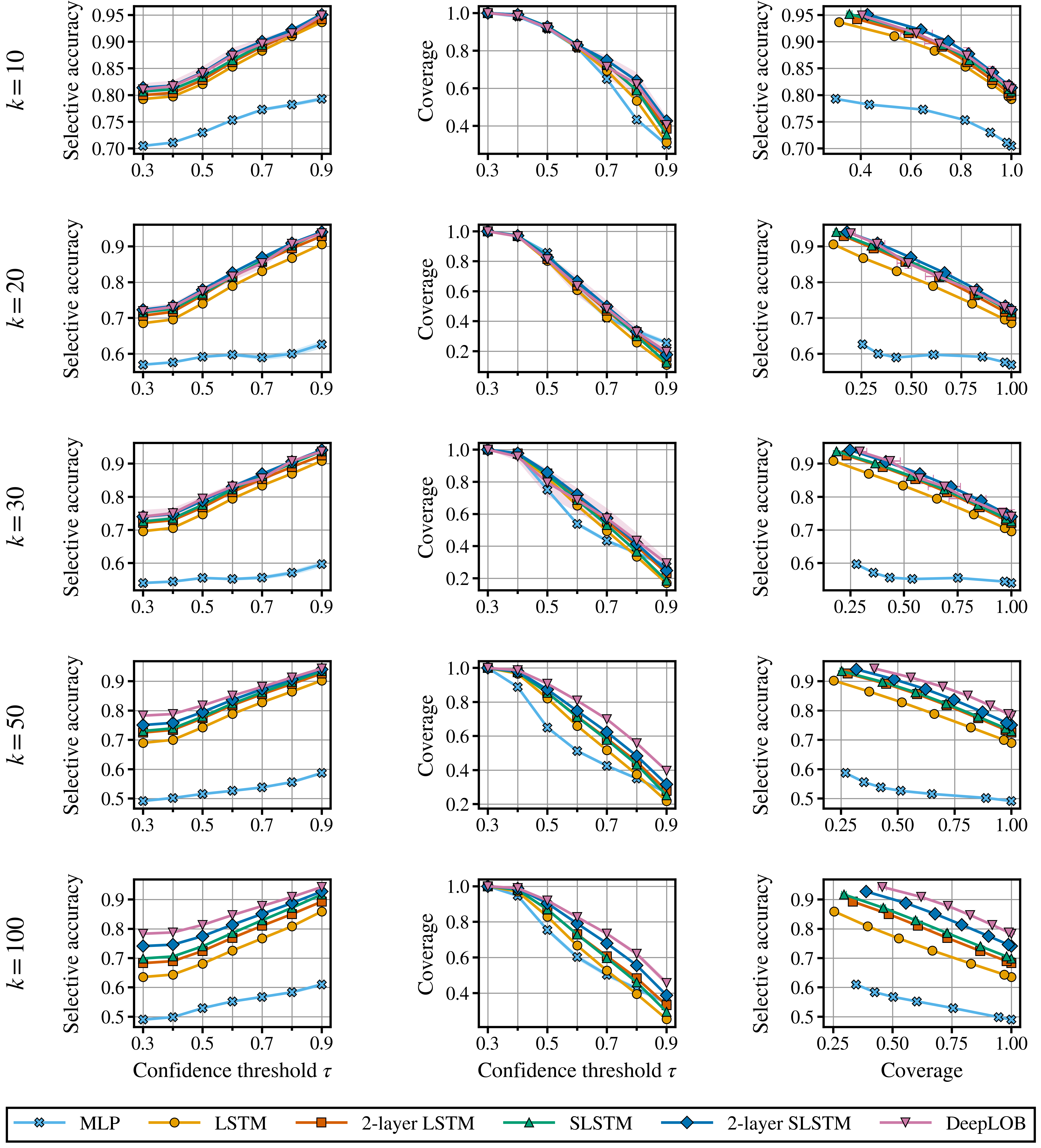}
    \caption{Performance of the compared models on \textsc{fi-2010} for prediction horizons $k=10,20,30,50,100$ (rows). \textbf{Left:} selective accuracy vs.\ confidence threshold $\tau$; \textbf{center:} coverage vs.\ $\tau$; \textbf{right:} selective accuracy vs.\ coverage. The averages over 10 trainings, with different seeds, are reported for each architecture.}
    \label{fig:all-on-fi-2010}
\end{figure*}

\begin{figure*}[t]
\centering
\includegraphics[width=\linewidth]{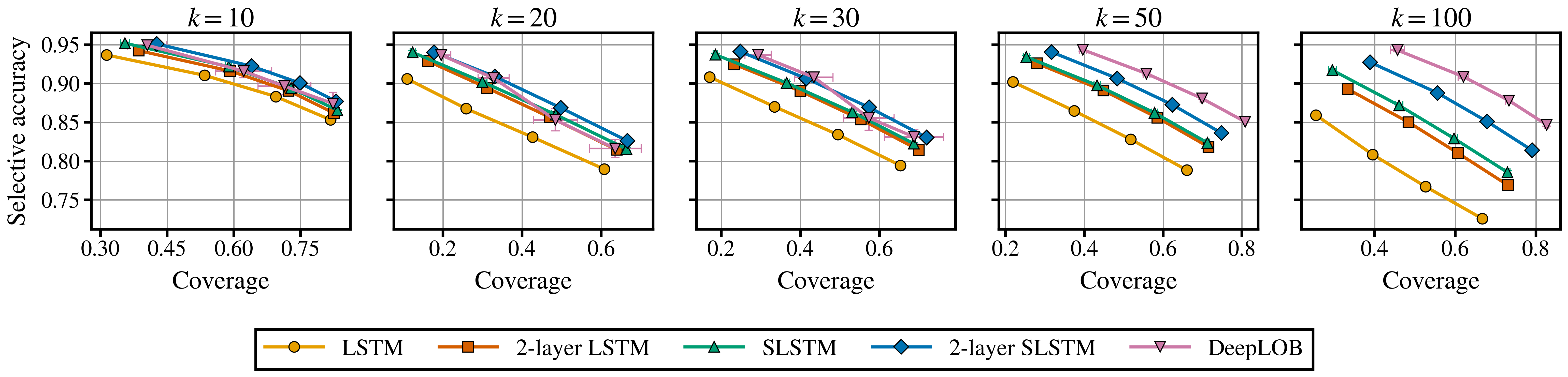}
\caption{Selective accuracy vs.\ coverage on \textsc{fi-2010} for prediction horizons $k=10,20,30,50,100$: enlarged view of the right column of Figure~\ref{fig:all-on-fi-2010}.}
\label{fig:acc-cov-zoom}
\end{figure*}

In this section we wish to compare the performances of \textsc{slstm}s on economic time series forecasting against their non-spectral counterparts. FI-2010 is the standard benchmark for this family of tasks, and it will also offer the occasion to compare the performance of the newly proposed  model against that of a well-tailored contender (DeepLOB).

\textsc{fi-2010}~\cite{ntakaris2018benchmark} is a dataset of \textit{Limit Order Book} (LOB) data for five stocks traded on Nasdaq Nordic (Helsinki), over ten trading days (June 2010). It records the ten best price levels on each side of the book, with the corresponding volumes. Following standard practice~\cite{Zhang2018DeepLOBDC}, the input of each model is the window of the $100$ most recent LOB snapshots (so data over a span of roughly $1000$ events, since the snapshots are taken every $10$ events). The task is to classify the future mid-price movement as upward, stationary, or downward (ternary classification); specifically, the label compares the current mid-price (i.e. the mid-price of the last LOB update seen) with the average mid-price over the next $k$ events, and the price behavior is deemed non-stationary if the absolute relative change exceeds $\theta$, with $\theta = 0.002$~\cite{ntakaris2018benchmark}. Labels are provided for five prediction horizons, $k \in \{10, 20, 30, 50, 100\}$: as $k$ grows the labels reach further into the future.\footnote{While FI-2010 is the established benchmark for limit-order-book forecasting \cite{ntakaris2018benchmark,Zhang2018DeepLOBDC,prata2024lobcast, tran2019tabl}, concerns have been raised about its labels: their threshold has been criticized \cite{prata2024lobcast}, they do not seem fully reproducible from their published definition \cite{deeplob_issue20} (possibly because the released files keep only one LOB snapshot for every 10 events), and they may partly depend on past prices already visible in the input windows \cite{deeplob_issue17}. Despite this, FI-2010 is universally recognized as a standard benchmark in the field, and the only dataset on which DeepLOB's code is publicly available \cite{deeplob_github}. Moreover, since our main goal is a comparison with state-of-the-art models such as DeepLOB, we adopt it as released.}

For this kind of task a straight accuracy measure is insufficient as a models' performance probe. Indeed, a \textit{classification-with-rejection} framework \cite{elyaniv2010foundations} is canonically regarded as more suited for contexts where abstention from action is a possibility (e.g. micro-trading). Furthermore, this framework expands the scalar accuracy metric into a more descriptive \textit{selective accuracy} profile, allowing for better comparisons between models.

Concretely, in \textit{selective classification} a model may abstain from predicting when its confidence is too low, giving up some coverage in exchange for a lower error rate. Formally, a selective classifier is a pair $(f, g)$, where $f: \mathcal{X} \to \mathcal{Y}$ is a classifier and $g: \mathcal{X} \to \{0,1\}$ is a selection function:
\begin{equation}
(f,g)(x) =
\begin{cases}
f(x) & \text{if } g(x) = 1,\\
\text{abstain} & \text{if } g(x) = 0.
\end{cases}
\end{equation}
In practice, $g$ is usually obtained by thresholding a confidence score $\kappa(x)$, i.e.\ $g_\tau(x) = \mathds{1}[\kappa(x) \geq \tau]$, and for neural classifiers $\kappa (x)$ is commonly just the maximum class probability given by the model acting on $x$ (the jargon for such $\kappa$ is \textit{softmax response} \cite{geifman2017selective}).

Given a distribution $P$ over $\mathcal{X} \times \mathcal{Y}$, and given a \textit{confidence threshold} $\tau$, the \textit{coverage} is the probability that the model does not abstain:
\begin{equation}
\phi(g_\tau) = \mathbb{E}_{P}\left[g_\tau(x)\right].
\end{equation}
Given a test dataset $\mathcal{D}_T$, the \textit{empirical coverage} $\hat{\phi}(g_\tau, \mathcal{D}_T)$ is just the fraction of $x \in \mathcal{D}_T$ for which $g_\tau(x)=1$. In the forthcoming discussion, we shall refer to the \textit{empirical coverage} $\hat{\phi}$ as just \textit{coverage}. On the same note, \textit{empirical selective accuracy} is just the accuracy computed on test samples for which $g_\tau(x)=1$. Again, in the following we shall drop the \textit{``empirical''} adjective for the sake of brevity.

Given this theoretical framework, the selective accuracy and the coverage as a function of $\tau$ appear as the natural measures of performance for tasks like the one contained in FI-2010. Furthermore, considering the empirical profile of selective accuracy as a function of coverage conveniently summarizes both profiles in one neat figure.

To the best of the authors' knowledge, these expanded metrics have not been yet employed in the literature devoted to LOB forecasting. Their popularization to this specific field of application is thus one of the main objectives of this work.

The performance obtained for the models under exam is reported in Figure \ref{fig:all-on-fi-2010} (an enlarged view of the accuracy-coverage profiles is given in Figure~\ref{fig:acc-cov-zoom}), see Appendix \ref{app:models-and-train} for the details regarding architectures and training procedures. We also report the performance of a standard \textit{Multi-Layer Perceptron} (\textsc{mlp}) as a baseline illustrating the results of an ill-suited neural architecture on this task.

Over short prediction horizons ($10$, $20$, and $30$ events ahead), the spectral \textsc{lstm} (\textsc{two-layer slstm}) consistently outperforms all other generalist models across the entire accuracy-coverage profile, matching or surpassing the performance of the tailored DeepLOB setting. Over longer horizons, our model continues to outperform all standard \textsc{lstm} and \textsc{mlp} baselines, although it trails DeepLOB on average. Still, tracing the record performance as a function of $\tau$ shows that, in the limit of confident action ($\tau \approx 1$), the accuracy of our model and the tailored one tend to collapse one on top of the other (see Table~\ref{tab:selacc}): the performance losses are almost negligible in this operational region. Indeed, where DeepLOB leads (long horizons), its advantage over the two-layer \textsc{slstm} shrinks as the confidence threshold grows: going from $\tau=0.6$ to $\tau=0.9$, the gap drops from $1.4$ to $0.3$ points at $k=50$, and from $3.3$ to $1.6$ points at $k=100$ (again see Table~\ref{tab:selacc}).

The generality of the \textsc{slstm} has practical value: \textit{top-of-the-book} and \textit{trade-and-quote} (\textsc{taq}) data are widely used in market microstructure studies~\cite{lee1991inferring}, and can serve as inputs for market forecasting tasks as well. Our spectral model can natively ingest these alternative data structures without the architectural modifications that specialized architectures like DeepLOB would require.

To further investigate the gap between standard \textsc{lstm}s and their spectral counterparts, it is instructive to probe emergent architectural differences directly rather than relying solely on performance metrics. Specifically, we assess deviations from a standard \textsc{lstm} structure using two observables. First, we examine the magnitudes of the hidden-layer eigenvalues ($\lambda_j \in \mathcal{L}^{(2)}$); values close to zero indicate that \textsc{sparcs} left the model topology unchanged during training. Second, we compute the hidden connectivity tensor $\Gamma$, defined element-wise as $\Gamma_{ijk} = \vert{}w_{ij}^{(2 \to 3)}\vert{}\vert{}w_{jk}^{(1 \to 2)}\vert{}$ \cite{peri2025sparcs}, where $w_{ij}^{(2 \to 3)}$ and $w_{jk}^{(1 \to 2)}$ denote the $(i,j)$ and $(j,k)$ entries of $\mathcal{W}_{32}$ and $\mathcal{W}_{21}$, respectively. From $\Gamma$, we derive the relevance of the $j$-th hidden neuron as $R_j = \sum_{i,k} \Gamma_{ijk}$, where $R_j = 0$ implies that no signal propagates through that neuron.

\begin{figure*}[t]
    \centering
    \subfloat[Hidden-layer eigenvalue norms $|\lambda_j|$.\label{fig:eigenvalues}]{\includegraphics[width=0.48\textwidth]{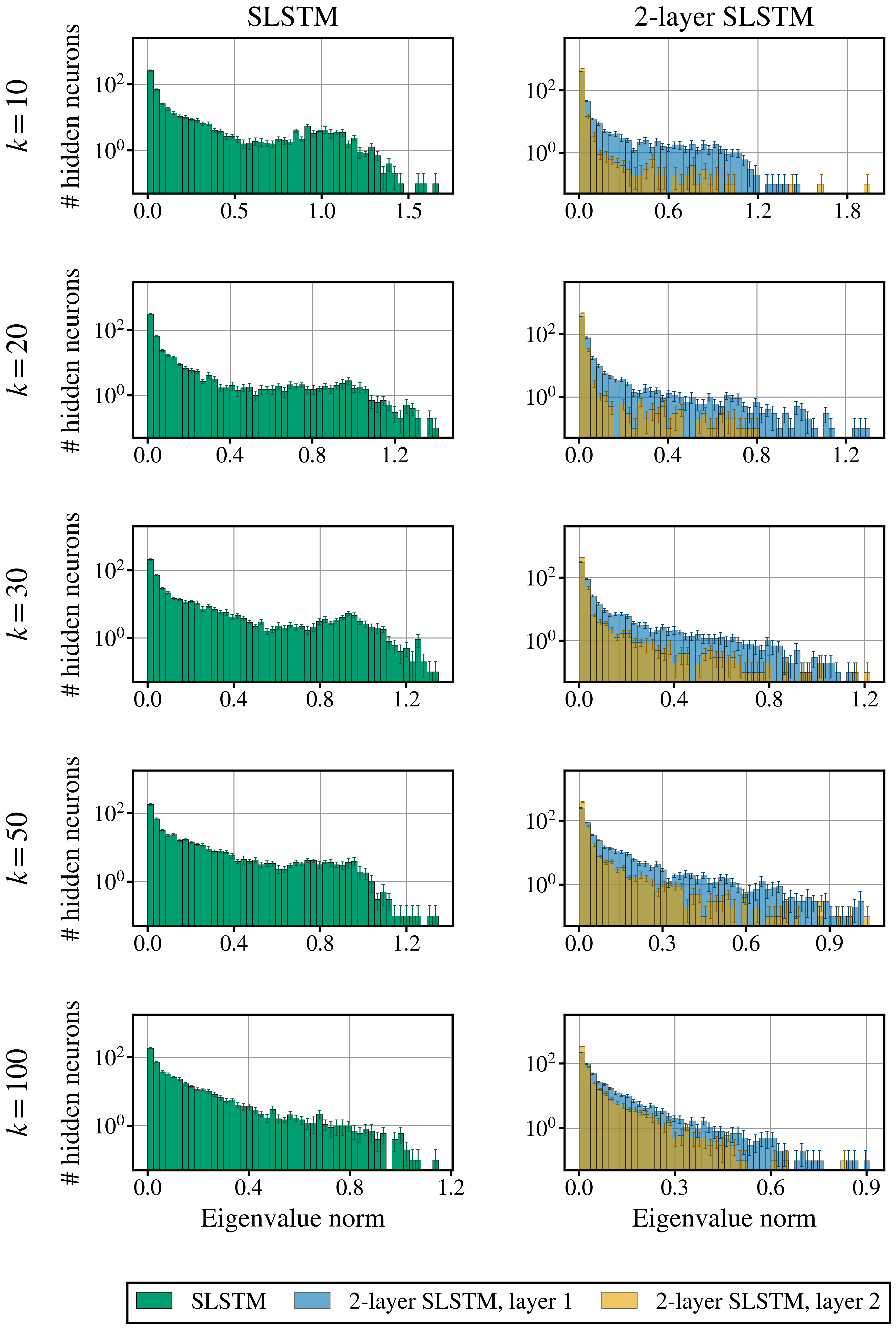}}
    \hfill
    \subfloat[Hidden neurons' relevances $R_j$.\label{fig:relevances}]{\includegraphics[width=0.48\textwidth]{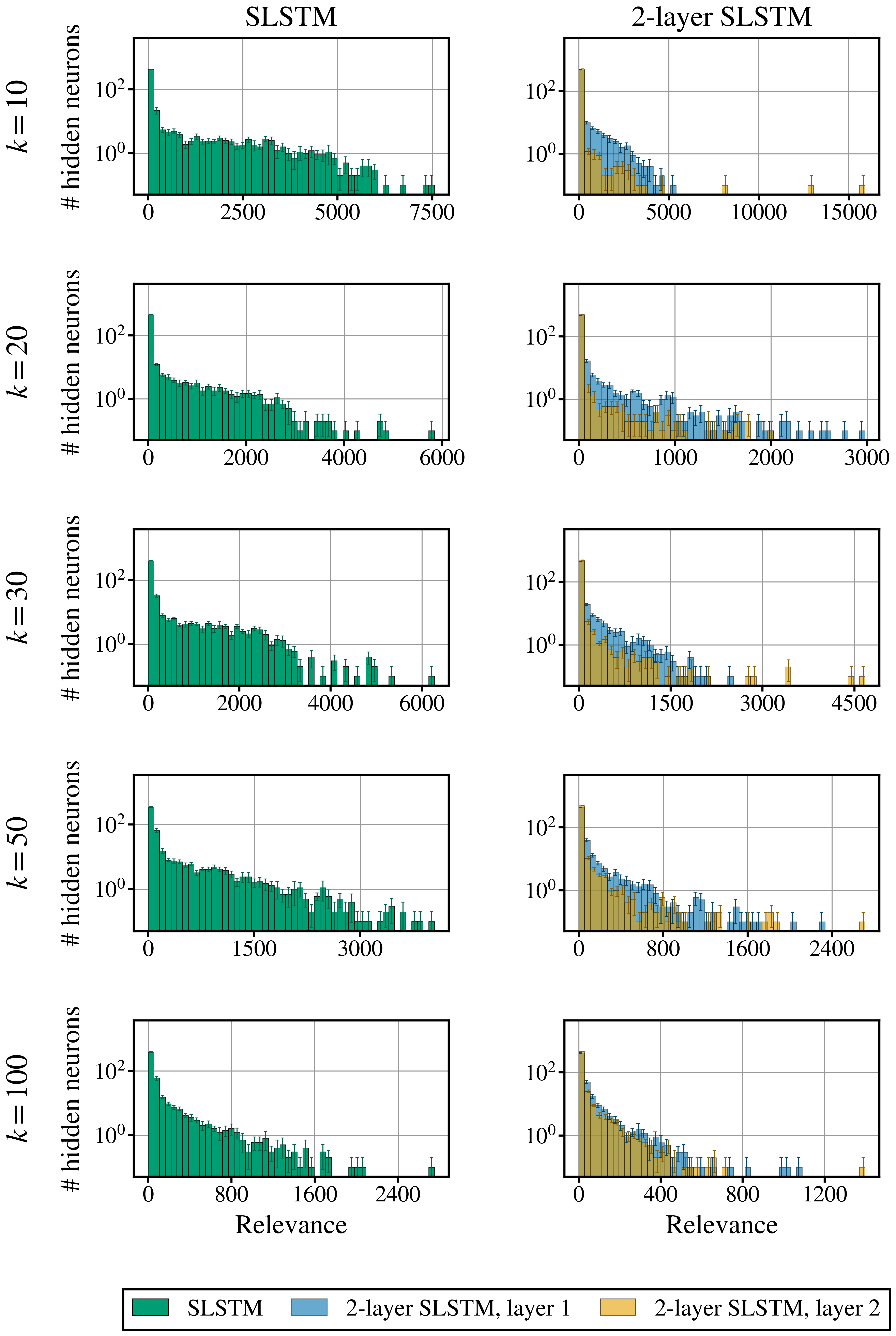}}
    \caption{Distributions (log scale) of (a) the norms of the hidden-layer eigenvalues and (b) the hidden neurons' relevances for the \textsc{slstm} (left columns) and for the first and second layer of the 2-layer \textsc{slstm} (right columns), trained on \textsc{fi-2010} with prediction horizons $k=10,20,30,50,100$ (rows). The averages over 10 trainings, with different seeds, are reported.}
    \label{fig:eigenvalues-relevances}
\end{figure*}

The histograms of the values of these two observables over the hidden neurons are reported in Figure \ref{fig:eigenvalues-relevances}. For every prediction horizon, the eigenvalue norms (Figure \ref{fig:eigenvalues}) show heavy-tailed distributions with zero mode: indeed \textsc{sparcs} reshaped the topology across training, but the resculpting was limited to the addition of few hidden neurons. The relevances (Figure \ref{fig:relevances}) display similar distributions, with a minority of hidden neurons carrying most of the signal. Nonetheless, these punctual inclusions enabled the system to gain substantial predictive power, as testified by the metrics commented above.

\begin{table*}[t]
    \newcommand{\best}[1]{\textcolor{green!50!black}{#1}}
    \newcommand{\second}[1]{\textcolor{blue!70!black}{#1}}
    \caption{Selective Accuracy (\%) at Confidence Thresholds $\tau=0.6$ and $\tau=0.9$ on \textsc{fi-2010}}
    \label{tab:selacc}
    \centering
    \renewcommand{\arraystretch}{1.2}
    \begin{tabular}{@{}lccccc@{}}
        \toprule
        Model & $k=10$ & $k=20$ & $k=30$ & $k=50$ & $k=100$ \\
        \midrule
        \multicolumn{6}{@{}l}{\textit{Confidence threshold} $\tau=0.6$} \\
        \addlinespace[2pt]
        \textsc{mlp} & $75.32\pm0.26$ & $59.76\pm0.43$ & $55.20\pm0.42$ & $52.64\pm0.25$ & $55.22\pm0.18$ \\
        \textsc{lstm} & $85.33\pm0.11$ & $78.96\pm0.14$ & $79.43\pm0.11$ & $78.83\pm0.22$ & $72.58\pm0.20$ \\
        2-layer \textsc{lstm} & $86.19\pm0.11$ & \second{$81.45\pm0.18$} & \second{$81.43\pm0.22$} & $81.83\pm0.16$ & $76.90\pm0.21$ \\
        \textsc{slstm} & \second{$86.55\pm0.07$} & \second{$81.57\pm0.20$} & \best{$82.25\pm0.13$} & $82.36\pm0.13$ & $78.55\pm0.20$ \\
        2-layer \textsc{slstm} & \best{$87.69\pm0.08$} & \best{$82.61\pm0.18$} & \best{$83.04\pm0.13$} & \second{$83.62\pm0.19$} & \second{$81.38\pm0.12$} \\
        \cmidrule(l{0pt}r{0pt}){1-6}
        DeepLOB & \best{$87.40\pm1.46$} & \best{$81.62\pm1.16$} & \best{$83.12\pm0.90$} & \best{$85.06\pm0.11$} & \best{$84.68\pm0.18$} \\
        \midrule
        \multicolumn{6}{@{}l}{\textit{Confidence threshold} $\tau=0.9$} \\
        \addlinespace[2pt]
        \textsc{mlp} & $79.28\pm0.40$ & $62.67\pm1.06$ & $59.66\pm0.94$ & $58.71\pm0.61$ & $61.00\pm0.72$ \\
        \textsc{lstm} & $93.67\pm0.14$ & $90.58\pm0.12$ & $90.84\pm0.12$ & $90.21\pm0.20$ & $85.93\pm0.26$ \\
        2-layer \textsc{lstm} & \second{$94.23\pm0.14$} & $92.88\pm0.12$ & $92.48\pm0.22$ & $92.60\pm0.20$ & $89.28\pm0.29$ \\
        \textsc{slstm} & \best{$95.18\pm0.15$} & \best{$94.01\pm0.19$} & \second{$93.71\pm0.19$} & \second{$93.42\pm0.18$} & $91.71\pm0.19$ \\
        2-layer \textsc{slstm} & \best{$95.09\pm0.09$} & \best{$94.01\pm0.12$} & \best{$94.10\pm0.13$} & \best{$94.05\pm0.21$} & \second{$92.74\pm0.14$} \\
        \cmidrule(l{0pt}r{0pt}){1-6}
        DeepLOB & \best{$94.91\pm0.46$} & \second{$93.66\pm0.07$} & \second{$93.67\pm0.24$} & \best{$94.34\pm0.16$} & \best{$94.29\pm0.23$} \\
        \bottomrule
    \end{tabular}
    \\[4pt]
    \begin{minipage}{0.75\textwidth}\footnotesize Values are mean $\pm$ \textsc{sem} over the 10 runs of each model. For each threshold $\tau$ and horizon $k$, the highest mean is in \textbf{green}, together with every model whose $\pm$SEM band overlaps it; the next best (and any model overlapping it) is in \textbf{blue}.\end{minipage}
\end{table*}

\section{Conclusions}
\label{sec:conclusions}

In this work we introduced spectral \textsc{lstm}s, in which the linear maps producing the gates' pre-activations are replaced by a neural architecture search module. This latter starts linear and recruits non-linear hidden neurons only when  required by the target task. Since the architecture search starts from the standard topology of an \textsc{lstm}, and always acts away from the long-term memory channel, an \textsc{slstm} can be viewed as a strict extension of an \textsc{lstm} which retains its long term memory capabilities as well as its input-agnostic nature.

On \textsc{fi-2010}, spectral \textsc{lstm} models always outperform their standard counterparts, and the gain grows with the labels' prediction horizon. Additionally, a single \textsc{slstm} layer outperforms, on average, two stacked standard \textsc{lstm}s at all horizons, suggesting that adaptively enriching the gates with non-linear mappings is more effective than simply adding depth by selecting a model with more \textsc{lstm} cells. Against a model tailored for handling this specific dataset (DeepLOB), the two-layer \textsc{slstm} is on par or better at short horizons, while at long horizons the advantage of the tailored model narrows as the confidence required for predicting increases; i.e. the gap between our model and the tailored one becomes small in the operational regime most relevant to market actors.

From a methodological standpoint, accuracy-coverage profiles are of utmost importance in contexts where agents can frequently abstain from action (such as micro-trading), and thus we advocate their adoption as a standard evaluation tool in the field of financial time series forecasting.

Despite their input-agnostic nature, in this work we applied spectral \textsc{lstm}s only to financial time series. We thus identify the application of \textsc{slstm}s to other time series datasets as a promising future line of research. In particular, investigating the performances of \textsc{slstm}s for regression tasks appears as a natural next step.

\section*{Acknowledgments}

The authors would like to acknowledge the support by \#\textsc{nextgenerationeu} (\textsc{ngeu}) funded by the Ministry of University and Research (\textsc{mur}), National Recovery and Resilience Plan (\textsc{nrrp}), project \textsc{mnesys} (PE0000006)--A multiscale integrated approach to the study of the nervous system in health and disease (DN.~1553 11.10.2022).

\section*{Code availability}

The code used to produce the results of this work is available at \url{https://github.com/gianluca-peri/lstm-nas-on-financial-ts}.

\clearpage
\onecolumn
\appendices

\section{The spectral parameterization of neural networks}
\label{app:spectral-param}

\subsection*{Spectral Parameterization for Adjacent Neural Layers}

Consider a weight matrix $W_{K \times N}$ of the links between neural layers of size $N$ and $K$. The spectral parameterization approach \cite{giambagli2021machine} leverages the implied adjacency matrix between the $N+K$ neurons of the underlying directed bipartite graph:
\begin{equation}
A = \begin{bmatrix}\mathbb{O}_{N \times N} & \mathbb{O} _{N \times K}\\W_{K \times N} & \mathbb{O}_{K \times K}\end{bmatrix}
\end{equation}
The $A$ matrix operates the forward pass on the global activation vector of the neural graph, usually called $\bm{a}$. Crucially, the forward pass of information mediated by $A$ is independent of its diagonal elements. This allows us to consider an augmented version of $A$, with non-zero diagonal entries, without modifying the activations' dynamics. We can then express the modified adjacency matrix in the form $A=\Phi \Lambda \Phi ^{-1}$, with $\Lambda$ diagonal eigenvalues matrix, and with $\Phi$:
\begin{equation}
    \Phi = \begin{bmatrix}\mathbb{I}_{N \times N} & \mathbb{O} _{N \times K}\\\phi_{K \times N} & \mathbb{I}_{K \times K}\end{bmatrix}
\end{equation}
where $\mathbb{I}$ denotes the identity matrix. At last, given that $\Phi ^{-1} = 2\mathbb{I} - \Phi$, it is easy to show that the weights $w_{ki}$, which populate the sub-diagonal block of $A$, can be written as:
\begin{equation}
    w_{ki} = (\lambda _i^{(in)} - \lambda _k^{(out)}) \phi_{ki},
\end{equation}
where $\lambda _i^{(in)}$ is the $i$-th element of the first portion of the eigenvalue diagonal (the first $N$), $\lambda _k^{(out)}$ is the $k$-th of the last one (the last $K$), and $\phi _{ki}$ is the $k,i$ element of the sub-diagonal block $\phi _{K \times N}$.

This novel parameterization offers the versatility to achieve a multitude of different goals, spanning  pruning techniques, input feature relevance detection, parameter reduction paradigms, and the training of dynamical systems \cite{chicchi2021training, buffoni2022spectral, chicchi2024automatic, peri2026spectralhigherorderneuralnetworks, chicchi2025deterministic}.

\subsection*{Global Spectral Parameterization of a Three Layer Neural Network}

We can generalize the spectral parameterization to a three layer geometry by considering an extended version of the eigenvector matrix $\Phi$ \cite{peri2025sparcs}; concretely, one with two sub-diagonal blocks instead of just one:
\begin{equation}
\Phi = \begin{bmatrix}
\mathbb{I}_{N \times N} & \mathbb{O}_{N \times K} & \mathbb{O}_{N \times M}\\
\phi^{(1)}_{K \times N} & \mathbb{I}_{K \times K} & \mathbb{O}_{K \times M}\\
\mathbb{O}_{M \times N} & \phi^{(2)}_{M \times K} & \mathbb{I}_{M \times M}
\end{bmatrix}.
\end{equation}
Noting that the associated eigenvalue matrix $\Lambda$ will, of course, have the following block structure:
\begin{equation}
\Lambda = \begin{bmatrix}
\mathcal{L}^{(1)}_{N \times N} & \mathbb{O}_{N \times K} & \mathbb{O}_{N \times M}\\
\mathbb{O}_{K \times N} & \mathcal{L}^{(2)}_{K \times K} & \mathbb{O}_{K \times M}\\
\mathbb{O}_{M \times N} & \mathbb{O}_{M \times K} & \mathcal{L}^{(3)}_{M \times M}
\end{bmatrix},
\end{equation}
direct calculation ($A=\Phi \Lambda \Phi^{-1}$) easily leads to the following adjacency matrix for the network
\begin{equation}
A = \begin{bmatrix}
\mathcal{L}^{(1)} & \mathbb{O} & \mathbb{O}\\
\phi^{(1)}\mathcal{L}^{(1)} - \mathcal{L}^{(2)}\phi^{(1)} & \mathcal{L}^{(2)} & \mathbb{O}\\
(\mathcal{L}^{(3)}\phi^{(2)} - \phi^{(2)}\mathcal{L}^{(2)})\phi^{(1)} & \phi^{(2)}\mathcal{L}^{(2)} - \mathcal{L}^{(3)}\phi^{(2)} & \mathcal{L}^{(3)}
\end{bmatrix}.
\end{equation}
Restricting our interest to the feedforward elements of the topology,\footnote{Like in the two-layer case, we could interpret $A$ like the discrete time evolution operator of a global activation vector $\bm{a}$, two applications of $A$ to $\bm{a}(t=0)$ would then encode the output signal in the last elements of $\bm{a}(t=2)$. In doing so, in the general setting the self-loops present on the diagonal of $A$ could become influential, but even in this picture we can recover an effective fully-feedforward topology by setting $\mathcal{L}^{(1)}=\mathbb{O}, \mathcal{L}^{(3)}=\mathbb{I}$, a choice of eigenvalues that is also compatible with \textsc{sparcs}.} we obtain the following spectral parameterization for the three bundles of connections of the network
\begin{equation}
\begin{aligned}
\mathcal{W}_{21} &= \phi^{(1)}\mathcal{L}^{(1)} - \mathcal{L}^{(2)}\phi^{(1)},\\
\mathcal{W}_{32} &= \phi^{(2)}\mathcal{L}^{(2)} - \mathcal{L}^{(3)}\phi^{(2)},\\
\mathcal{W}_{31} &= (\mathcal{L}^{(3)}\phi^{(2)} - \phi^{(2)}\mathcal{L}^{(2)})\phi^{(1)}.
\label{eq:app-3l-spectral-param}
\end{aligned}
\end{equation}

\section{Spectral Architecture Search}
\label{app:sparcs}

As explained in the main body of the text, we can use the spectral parameterization \eqref{eq:app-3l-spectral-param} to perform a sort of neuron-wise differentiable architecture search on three-layer neural networks: if we \textit{set} $\mathcal{L}^{(1)}=\mathbb{O}$ and \textit{initialize} $\mathcal{L}^{(2)}=\mathbb{O}$ we obtain a training environment where the initial object undergoing optimization behaves like a linear perceptron (only $\mathcal{W}_{31}$ connects the input layer to the output layer), but that can evolve to a non-linear three-layer \textsc{mlp}, equipped with skip-connections. We can incentivize the training procedure to select the minimal working topology by applying $\ell_1$ regularization to the $\mathcal{L}^{(2)}$ eigenvalues (i.e. adding a penalty $\sum _i |\lambda_i^{(2)}|$ to the training's loss function). Empirically, this method not only gives rise to functional networks, but it also typically yields compact architectures \cite{peri2025sparcs}.

\section{Architectures and Training Protocol}
\label{app:models-and-train}

The details regarding the deployed architectures are reported in Table~\ref{tab:models}. All of them have been trained with the same procedure, summarized in Table~\ref{tab:training}; early stopping was always reached.

\begin{table}[H]
\caption{Architectures of the Compared Models}
\label{tab:models}
\centering
\renewcommand{\arraystretch}{1.2}
\setlength{\defaultaddspace}{5pt} 
\begin{tabularx}{\textwidth}{@{}l>{\raggedright\arraybackslash}X@{}}
\toprule
Model & Architecture \\
\midrule
\texttt{mlp} & BatchNorm~\cite{ioffe2015batchnorm} (over the $d=40$ input features) $\to$ Flatten ($T d = 4000$) $\to$ FC($4000,64$) $\to$ ReLU $\to$ FC($64,64$) $\to$ ReLU $\to$ FC($64,3$) \\
\addlinespace
\texttt{lstm} & BatchNorm (over the $d=40$ input features) $\to$ \textsc{lstm}($40\to64$), one layer $\to$ last hidden state $\to$ FC($64,3$) \\
\addlinespace
\texttt{multilayerlstm} & BatchNorm (over the $d=40$ input features) $\to$ two stacked \textsc{lstm} layers ($40\to64\to64$) $\to$ last hidden state of the top layer $\to$ FC($64,3$) \\
\addlinespace
\texttt{spectrallstm} & BatchNorm (over the $d=40$ input features) $\to$ \textsc{slstm}($40\to64$), one layer $\to$ last hidden state $\to$ FC($64,3$) \\
\addlinespace
\texttt{multilayerspectrallstm} & BatchNorm (over the $d=40$ input features) $\to$ two stacked \textsc{slstm} layers ($40\to64\to64$) $\to$ last hidden state of the top layer $\to$ FC($64,3$) \\
\addlinespace
\texttt{deeplob} & convolutional blocks, with BatchNorms, and inception module \cite{Zhang2018DeepLOBDC, deeplob_github} $\to$ \textsc{lstm}($192\to64$) $\to$ last hidden state $\to$ FC($64,3$) \\
\bottomrule
\end{tabularx}
\end{table}

\begin{table}[H]
\caption{Training Protocol Shared by All Models}
\label{tab:training}
\centering
\renewcommand{\arraystretch}{1.2}
\setlength{\defaultaddspace}{5pt} 
\begin{tabularx}{\textwidth}{@{}l>{\raggedright\arraybackslash}X@{}}
\toprule
Item & Setting \\
\midrule
Data & FI-2010, in the version distributed by the DeepLOB authors~\cite{deeplob_github} \\
\addlinespace
Split & first 7 days: first 80\% in time for training, last 20\% for validation; last 3 days for test\\
\addlinespace
Loss & cross-entropy; (\textit{note:} for the \textsc{slstm} models, leveraging \textsc{sparcs} implies adding $r\sum_j\lvert(\mathcal{L}^{(2)})_{jj}\rvert$, with $r=10^{-5}$, to the loss) \\
\addlinespace
Optimizer & Adam~\cite{kingma2015adam} with starting learning rate $10^{-3}$\\
\addlinespace
Batch size & 64; training set reshuffled at every epoch, last incomplete batch dropped \\
\addlinespace
Gradient clipping & global $\ell_2$ norm clipped to $1$~\cite{pascanu2013difficulty} \\
\addlinespace
Learning rate schedule & halved after 5 epochs without improvement of the validation loss\\
\addlinespace
Early stopping & after 10 epochs without improvement of the validation loss (at most 200 epochs)\\
\addlinespace
Model selection & weights with the lowest validation loss (cross-entropy only), then evaluated on the test set \\
\addlinespace
Repetitions & 10 independent runs for each model and horizon (different seeds)\\
\bottomrule
\end{tabularx}
\end{table}

\clearpage

\bibliographystyle{IEEEtran}
\bibliography{bibliography}

\end{document}